\pdfoutput=1
\documentclass[11pt,a4paper]{article}
\usepackage[T1]{fontenc}
\usepackage{lmodern}
\usepackage[margin=2.5cm]{geometry}
\usepackage{microtype}
\usepackage{amsmath,amssymb}
\usepackage{booktabs}
\usepackage{graphicx}
\usepackage{xcolor}
\usepackage[most]{tcolorbox}
\usepackage{fancyhdr}
\usepackage{enumitem}
\usepackage{caption}
\usepackage[hidelinks]{hyperref}
\usepackage{array}
\setlist{itemsep=2pt,topsep=4pt}

\definecolor{plainbg}{HTML}{FBF8F0}
\definecolor{plainrule}{HTML}{C9A227}
\definecolor{notebg}{HTML}{F2F5FA}
\definecolor{noterule}{HTML}{2A78D6}
\definecolor{fixbg}{HTML}{FDF1EC}
\definecolor{fixrule}{HTML}{EB6834}

\newtcolorbox{plain}{enhanced,breakable,colback=plainbg,colframe=plainbg,borderline west={2pt}{0pt}{plainrule},
  sharp corners,left=8pt,right=8pt,top=5pt,bottom=5pt,fontupper=\small,before skip=6pt,after skip=10pt}
\newtcolorbox{note}{enhanced,breakable,colback=notebg,colframe=noterule!60,boxrule=0.5pt,
  sharp corners,left=8pt,right=8pt,top=6pt,bottom=6pt,fontupper=\small}
\newtcolorbox{keybox}{enhanced,breakable,colback=notebg,colframe=noterule!60,boxrule=0.5pt,sharp corners,
  left=8pt,right=8pt,top=6pt,bottom=6pt}
\newcommand{\plainterms}{\textbf{In plain terms.}\ }

\newcommand{\Nact}{N_{\mathrm{act}}}
\newcommand{\Ntot}{N_{\mathrm{total}}}
\newcommand{\Wb}{W_{\mathrm{bytes}}}
\newcommand{\BW}{\mathrm{BW}}
\newcommand{\FL}{\mathrm{FLOPS}}
\newcommand{\MFU}{\mathrm{MFU}}
\newcommand{\Pout}{P_{\mathrm{out}}}

\hypersetup{pdftitle={Tokenomics 1: The Arithmetic of Large Language Model Inference (revised edition)},pdfauthor={Rajat Sainju}}

\begin{document}
\thispagestyle{empty}
\begin{center}
{\LARGE\bfseries Tokenomics 1: The Arithmetic of\\[2pt] Large Language Model Inference}\\[8pt]
{\large Roofline Limits, KV-Cache Economics, and What API Prices Reveal about Model Size}\\[14pt]
{\large Rajat Sainju}\\[3pt]
Advanced Photon Source, Argonne National Laboratory\\
Lemont, IL 60439, USA\\[10pt]
Revised edition, November 2026 \quad(first edition: August 2026)
\end{center}

\begin{abstract}
\noindent This note develops, from first principles, the quantitative framework that governs the cost and speed of serving large language models, and then inverts it to ask what published API prices reveal about closed-weight models. A roofline decomposition of decoding into three terms---weight fetch, KV-cache fetch, and arithmetic---yields the latency and cost-per-token curves of every serving regime, a critical batch size $B^\dagger \approx 300\,S$ for a mixture-of-experts model of sparsity $S$, a context length $L_c$ beyond which decoding cannot become compute-bound at any batch size, and a third limit, set by memory capacity, that often binds first. We treat tensor, expert, and pipeline parallelism, separating the training pipeline bubble from decode serving, where the bubble vanishes in steady state but its cost reappears as latency and required concurrency. A lifecycle ledger places pretraining, reinforcement learning, and inference in one accounting identity. From the roofline we derive a ceiling on KV-cache bytes per token, $\kappa^\star = 2\Nact/(L\,R)$---about 3.3\,kB at 100\,B active parameters and 200\,K context---and show that five released full- or latent-attention models exceed their own ceilings at 128\,K context by 24--170$\times$, while a hybrid linear-attention design closes the gap to roughly 5$\times$. We then invert the framework. Direct inversion of price to parameter count errs by 2.5--12$\times$ on models with disclosed specifications; calibration against an open-weight anchor is more robust but remains an order-of-magnitude bracket. Applied to prices current on 11 November 2026 it gives $\sim$70\,B (Claude Sonnet 5.5, GPT-6.1 Sol) to $\sim$350\,B (GPT-6 Astra) active parameters. We add three further price observables---cache-hit discounts, long-context surcharges, and fast-mode premiums---show that ``tokens per second'' is a function of batch size and context length rather than a scalar, and argue that reasoning-effort controls allocate inference-time tokens rather than alter architecture.

\end{abstract}

\begin{note}
\textbf{Provenance and series.} This is the first in a planned series on the economics of token generation. The framework is not original to this note. The decomposition of decode time into weight fetch, KV fetch, and arithmetic, and the strategy of inferring model properties from API prices, follow Pope et al.\ \cite{pope2023} and Pope's blackboard lecture with Patel \cite{patelpope2026}. The contribution is consolidation: one consistent notation, a backtest showing that the naive price inversion fails, a calibrated replacement, and numbers for models priced as of November 2026.

\smallskip
\textbf{What changed in this edition.} The first edition contained a factor-of-two error in the KV ceiling, an incorrect cost floor, mislabelled and partly wrong figures, a misattributed effort formula, an over-count in the memory-feasibility check, and prices that have since changed. All are corrected; Appendix~\ref{app:errata} lists every change. New material covers the MoE critical batch size, the capacity limit, tensor and expert parallelism, decode-time pipelining, real-model KV ceilings, hybrid attention, and three new price observables. Every figure is now generated from the equations in the text by a single script (Appendix~\ref{app:repro}).

\smallskip
\textbf{How to read this note.} Every section opens with a shaded \emph{In plain terms} box giving the intuition with no notation. A reader who wants only the ideas can follow those boxes end to end; a reader who wants the algebra can skip them. Neither path omits anything essential.
\end{note}

\newpage
\tableofcontents
\newpage

\section{Introduction}

\begin{plain}
\plainterms A modern accelerator is a workshop with a thousand fast machinists and one narrow door. The machinists can finish about three hundred jobs in the time it takes one byte of material to come through that door, so the shop's output is set by the door, not by the workers. Nearly everything in this note follows from that one fact. Whenever you wonder why some inference trick exists, the answer is usually that somebody was trying to get more work out of each byte that came through the door.
\end{plain}

The economics of deploying a large language model are governed by a few hardware ratios and a handful of architectural choices. Most of the apparent complexity of serving decisions---what batch size to run, how long a context to support, which attention variant to adopt, how to price the result---collapses once one writes down the memory and compute terms of a single decode step.

That reduction is the organising idea of this note. The classical roofline model \cite{williams2009} separates compute-bound from bandwidth-bound kernels by comparing arithmetic intensity with a hardware ridge point; Pope et al.\ \cite{pope2023} adapted it to Transformer decoding, where the intensity is set jointly by model size, batch size, and context length. We follow that line and then push it in a direction that has circulated informally \cite{patelpope2026}: because the irreducible per-token cost scales with the active parameter count, published API prices are an observable that constrains an otherwise undisclosed architectural quantity.

\subsection{Contributions}
\begin{enumerate}
\item A consolidated derivation of the decode roofline (Section~\ref{sec:roofline}), including the critical batch size for sparse models, the crossover context length $L_c$, and the memory-capacity limit.
\item A treatment of parallelism that maps model structure onto the rack (Section~\ref{sec:parallel}) and distinguishes training bubbles from decode-time pipelining.
\item The KV-cache ceiling (Section~\ref{sec:kvceiling}) and a comparison of six released architectures against their \emph{own} ceilings (Section~\ref{sec:attention}, Figure~\ref{fig:kv}).
\item A backtest showing that direct price-to-size inversion errs by 2.5--12$\times$, a calibrated replacement, and estimates for current frontier models (Section~\ref{sec:inversion}).
\item Three further price observables---cache hits, long-context surcharges, and fast-mode premiums---read through the same framework (Section~\ref{sec:observables}).
\end{enumerate}

\subsection{Notation and the central quantity}
$\Nact$ denotes parameters active in one forward pass and $\Ntot$ the total; they differ for mixture-of-experts (MoE) models \cite{shazeer2017,fedus2022}, with sparsity $S\equiv\Ntot/\Nact$. $B$ is the batch size (concurrent sequences), $L$ the context length, $b$ the bytes stored per weight, and $\kappa$ the KV-cache bytes per token for the whole model. A full symbol list is in Appendix~\ref{app:notation}. Numerical examples use an H100-class accelerator ($\sim$989\,TFLOP/s dense bf16, $\sim$3.35\,TB/s HBM) unless stated; Table~\ref{tab:hw} gives newer parts.

\begin{keybox}
\textbf{Central quantity.} The ratio of arithmetic throughput to memory bandwidth---the hardware ridge point \cite{williams2009}---is
\[
R \equiv \frac{\FL}{\BW} \approx \frac{989\times10^{12}}{3.35\times10^{12}} \approx 300~\frac{\text{FLOP}}{\text{byte}}\qquad\text{(H100, bf16).}
\]
An accelerator can perform about 300 operations in the time it takes to read one byte. Any computation that supplies fewer than 300 FLOP per byte moved is bandwidth-starved. $R$ depends on the arithmetic precision: it doubles at fp8 and again at fp4, while bytes per weight halve (Table~\ref{tab:hw}).
\end{keybox}

\section{The Roofline Decomposition of Decoding}\label{sec:roofline}

\begin{plain}
\plainterms Producing one word takes three things: hauling the model's weights out of memory, hauling out the stored history of each conversation, and doing the arithmetic. The weights come out once per step however many conversations you serve, like heating one oven whether you bake one loaf or fifty. So serving one user is wasteful: you paid for the oven and baked one loaf. But each conversation's history belongs to that conversation alone, so you pay for it per user, and no clever batching makes it go away. A third limit hides behind these two: the memory has a fixed size, so long conversations crowd each other out and cap how many you can bake at once.
\end{plain}

\subsection{Three additive terms}
Consider one step of autoregressive decoding in a Transformer \cite{vaswani2017}: the model emits one token for each of the $B$ sequences in the batch. Three costs are incurred.

\paragraph{Weight fetch.} Every weight used in the step is read from memory once, whatever the batch size, because the same matrix multiplies all $B$ activation vectors:
\begin{equation}
t_{\mathrm{weight}} = \frac{\Wb}{\BW},\qquad \frac{\partial t_{\mathrm{weight}}}{\partial B}=0.\label{eq:tw}
\end{equation}
For a dense model $\Wb = b\,\Nact$. For an MoE model the weights read depend on which experts the batch touches. With $E$ experts per layer and $k$ routed per token, a batch of $B$ tokens touches on average $E\,[1-(1-k/E)^B]$ of them, which approaches all $E$ once $B\gtrsim E/k$ (about 32 tokens for DeepSeek-V3's 256 experts with 8 active \cite{deepseekv3}). At the batch sizes that matter, therefore, $\Wb \approx b\,\Ntot$ while the arithmetic still scales with $\Nact$. This asymmetry is the root of the large batch sizes of sparse models (Section~\ref{sec:bcrit}). Equation~\eqref{eq:tw} sets the latency floor: no step can finish faster than one pass of the weights through memory.

\paragraph{KV-cache fetch.} Attention at each step reads the keys and values of all earlier positions. Each sequence owns a private cache of $L$ positions:
\begin{equation}
t_{\mathrm{KV}} = \frac{B\,L\,\kappa}{\BW}.\label{eq:tkv}
\end{equation}
This term makes long-context serving hard; $\kappa$ is what attention-variant design \cite{shazeer2019,ainslie2023,deepseekv2} and cache management \cite{kwon2023,liu2023} try to shrink.

\paragraph{Arithmetic.} The matrix multiplications cost $\approx 2\Nact$ FLOP per token (one multiply and one add per parameter), hence $2B\Nact$ per step:
\begin{equation}
t_{\mathrm{compute}} = \frac{2B\Nact}{\FL\cdot\MFU}.\label{eq:tc}
\end{equation}
Model FLOP utilisation (MFU) absorbs the gap between peak and achieved arithmetic. Equation~\eqref{eq:tc} omits the attention score and value products, about $4\,n_{\mathrm{layers}}\,d_{\mathrm{attn}}\,L$ FLOP per token. They are small beside $2\Nact$ until $L$ approaches $\Nact/(2n_{\mathrm{layers}}d_{\mathrm{attn}})$, and in decode they run at the low intensity of the KV fetch they accompany, so they add to the memory side in practice.

\subsection{Two regimes and the critical batch size}\label{sec:bcrit}
\begin{figure}[t]\centering
\includegraphics[width=\textwidth]{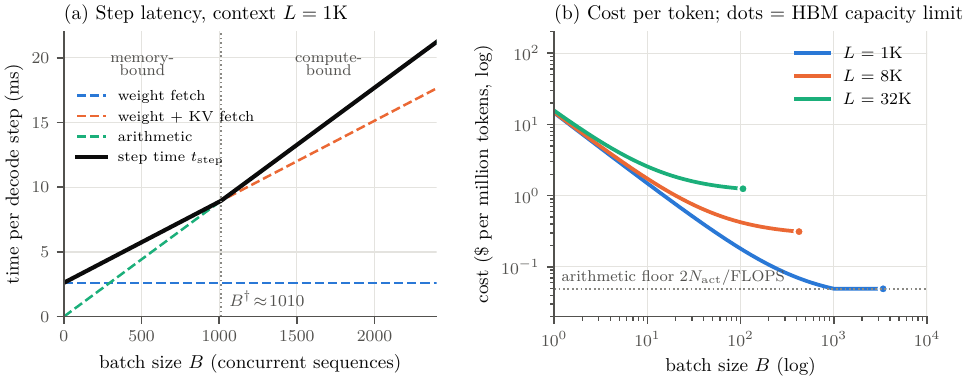}
\caption{Decode roofline for the worked example (dense 70\,B, GQA-8, fp8, one 8$\times$H100 node, $\MFU=1$, \$2.50 per GPU-hour). (a) At 1\,K context the step time (black) is the larger of memory time (weight plus KV fetch, orange) and arithmetic (green). Weight fetch is flat and sets the latency floor; the kink is $B^\dagger$ of Eq.~\eqref{eq:bdag}. (b) Cost per token, Eq.~\eqref{eq:cost}, for three context lengths; each curve stops at the capacity limit $B_{\max}$ of Eq.~\eqref{eq:bmax}. Only the 1\,K curve reaches the arithmetic floor. At 32\,K the cheapest achievable token costs about 25$\times$ more, set by KV traffic and by the small batch that fits.}\label{fig:roofline}
\end{figure}

If memory traffic and arithmetic overlap perfectly, the step time is
\begin{equation}
t_{\mathrm{step}}(B) \approx \max\{\,t_{\mathrm{weight}}+t_{\mathrm{KV}},\; t_{\mathrm{compute}}\,\}.\label{eq:step}
\end{equation}
This is an optimistic bound; real kernels overlap imperfectly. Both $t_{\mathrm{KV}}$ and $t_{\mathrm{compute}}$ grow linearly in $B$, so whether the arithmetic ever overtakes memory depends on their slopes. It does so at the critical batch size
\begin{equation}
B^\dagger = \frac{\Wb/\BW}{\dfrac{2\Nact}{\FL\cdot\MFU}-\dfrac{L\kappa}{\BW}},\label{eq:bdag}
\end{equation}
which exists only when the denominator is positive, that is, when the context is shorter than
\begin{equation}
L_c = \frac{2\Nact}{R_{\mathrm{eff}}\,\kappa},\qquad R_{\mathrm{eff}}\equiv\frac{\FL\cdot\MFU}{\BW}.\label{eq:Lc}
\end{equation}
Beyond $L_c$, each added sequence brings more KV bytes than its arithmetic can hide, and decoding is memory-bound at every batch size. Figure~\ref{fig:roofline}(a) shows the short-context case.

\paragraph{Worked example.} A dense 70\,B model with GQA-8 attention over 80 layers \cite{llama3}, fp8 weights and fp8 KV cache ($\kappa = 160$\,KiB per token), on one 8$\times$H100 node with fp8 arithmetic and $\MFU=1$: $L_c \approx 1.4$\,K tokens. At $L=1$\,K, $B^\dagger\approx 1{,}000$. At any context longer than about 1.4\,K this model never becomes compute-bound. That is the normal state of production decoding, not a corner case.

\paragraph{The sparse-model rule.} At short context ($L\kappa$ negligible) Eq.~\eqref{eq:bdag} reduces, with $\Wb = b\,\Ntot$, to
\begin{equation}
B^\dagger \approx \frac{b\,R_{\mathrm{eff}}}{2}\cdot\frac{\Ntot}{\Nact} = \frac{b\,R_{\mathrm{eff}}}{2}\;S.\label{eq:bmoe}
\end{equation}
The prefactor $bR/2$ is remarkably stable. Vendors double peak FLOP/s each time they halve the number format, so $b\cdot R$ stays nearly constant when weights and arithmetic use the same precision (Table~\ref{tab:hw}). With $bR/2\approx300$ this gives Pope's rule $B^\dagger\approx 300\,S$ \cite{patelpope2026}: about 5{,}400 concurrent sequences for DeepSeek-V3 ($S=18$), and 8{,}000--9{,}500 for Kimi K3 and K2 ($S=27$--31). Here $B$ counts sequences across the whole model replica; each expert sees only about $Bk/E$ of them.

\begin{table}[h]\centering\small
\caption{Peak dense arithmetic, bandwidth, and capacity per accelerator, and the prefactor $bR/2$ of Eq.~\eqref{eq:bmoe} at matched weight and arithmetic precision. Vendor peak figures \cite{nvidiah100,nvidiablackwell,klockwood,getdeploying}; achieved values are lower.}\label{tab:hw}
\begin{tabular}{lrrrrrrr}
\toprule
Accelerator & HBM & BW & \multicolumn{3}{c}{Dense PFLOP/s} & $R$ (FLOP/B) & $bR/2$\\
\cmidrule(lr){4-6}
 & (GB) & (TB/s) & bf16 & fp8 & fp4 & bf16 / fp8 / fp4 & bf16 / fp8 / fp4\\
\midrule
H100 SXM & 80 & 3.35 & 0.99 & 1.98 & --- & 295 / 591 / --- & 295 / 295 / ---\\
B200 (HGX) & 180 & 8.0 & 2.25 & 4.5 & 9.0 & 281 / 562 / 1125 & 281 / 281 / 281\\
GB300 (B300) & 288 & 8.0 & 2.5 & 5.0 & 15.0 & 312 / 625 / 1875 & 312 / 312 / 469\\
\bottomrule
\end{tabular}
\end{table}

The exception in Table~\ref{tab:hw} is fp4 on Blackwell Ultra, whose arithmetic tripled rather than doubled. That raises $B^\dagger$ by half for fp4-served models such as Kimi K3, whose released weights are MXFP4 \cite{kimik3}.

\subsection{The third limit: memory capacity}
The batch cannot grow without bound, because every sequence's cache must fit beside the weights:
\begin{equation}
B_{\max} = \frac{\mathrm{HBM}-\Wb}{L\,\kappa}.\label{eq:bmax}
\end{equation}
In the worked example, 570\,GB remain after the weights, so $B_{\max}\approx 3{,}400$ at 1\,K context, 425 at 8\,K, and 106 at 32\,K. At long context the capacity limit binds well before $B^\dagger$ could be reached, so the weight fetch is never fully amortised either. Capacity is why a long context costs more than its KV bandwidth alone suggests.

\subsection{Cost per token}
Dividing Eq.~\eqref{eq:step} by $B$ converts latency into unit cost:
\begin{equation}
\frac{t_{\mathrm{step}}}{B} = \max\Big\{\underbrace{\frac{\Wb}{B\,\BW}}_{\propto 1/B}+\underbrace{\frac{L\kappa}{\BW}}_{\text{batch-independent}},\;\underbrace{\frac{2\Nact}{\FL\cdot\MFU}}_{\text{constant}}\Big\}.\label{eq:cost}
\end{equation}
Three conclusions organise everything downstream.
\begin{enumerate}
\item \textbf{Batching is the main economic lever, but it acts only on weights.} The weight term falls as $1/B$, so serving at $B=1$ is very inefficient, and sparse models want thousands of concurrent sequences (Eq.~\eqref{eq:bmoe}).
\item \textbf{Batching does nothing for the KV term.} Per-token KV cost is independent of $B$ and linear in $L$. Long context can be made cheaper only by reducing $\kappa$ (Section~\ref{sec:attention}) or by reusing cache (Section~\ref{sec:observables}).
\item \textbf{The cost floor is set by whichever per-token term is larger.} As $B$ grows (capacity permitting),
\begin{equation}
\lim_{B\to\infty}\frac{t_{\mathrm{step}}}{B} = \max\Big\{\frac{L\kappa}{\BW},\;\frac{2\Nact}{\FL\cdot\MFU}\Big\}.\label{eq:floor}
\end{equation}
Only below $L_c$ is this the arithmetic floor proportional to $\Nact$. Section~\ref{sec:inversion} relies on that proportionality, so price inversion is cleanest for workloads dominated by short contexts.
\end{enumerate}
The tension is explicit. Small $B$ gives low latency and ruinous unit cost; large $B$ gives low unit cost and rising latency. Production systems operate near $B^\dagger$ when the context allows, and near $B_{\max}$ when it does not. Continuous batching and paged cache allocation \cite{kwon2023} hold the system near the chosen point as requests arrive and finish.

\section{Parallelism: Where the Model Meets the Rack}\label{sec:parallel}

\begin{plain}
\plainterms A frontier model is too big for one chip, so it is cut into pieces. How you cut it should follow how chatty each piece is. Pieces that must talk constantly---halves of one big matrix, or experts that swap tokens every layer---go on chips joined by the fastest links, usually inside one rack. Pieces that talk rarely---consecutive blocks of layers---can sit further apart, like stations on an assembly line. The assembly line has a well-known flaw in training: workers stand idle while the line fills and empties. In serving you can keep the line full by sending several independent groups of users through it in turn, but each user's word now has to visit every station, and you need several groups waiting to keep everyone busy.
\end{plain}

Section~\ref{sec:roofline} treated the weights as if they sat on one device. At frontier scale they do not, and the split determines both which communication links are stressed and how much memory each device has left for KV cache.

\subsection{Inside the scale-up domain: tensor and expert parallelism}
A \emph{scale-up domain} is the set of accelerators joined by the fastest all-to-all links---8 GPUs in an HGX node, or 72 in an NVL72 rack, which pools about 13.4\,TB (GB200) to 20.7\,TB (GB300) of HBM. Beyond it, a \emph{scale-out} network connects racks at several times lower bandwidth per device; Pope puts the gap at about 8$\times$ \cite{patelpope2026}.

\emph{Tensor parallelism} splits individual weight matrices across devices and needs a collective after every layer \cite{shoeybi2019}, so it stays inside the scale-up domain. \emph{Expert parallelism} places different experts on different devices \cite{lepikhin2020}. Every MoE layer then performs an all-to-all exchange, since any token may route to any expert. That traffic pattern suits a fully connected rack and suffers across the scale-out network, which is why a rack is a natural boundary for an MoE layer \cite{patelpope2026}. The data centre provides a generic shape---fast domains joined by slower links---and the model's owner maps the model onto it. Architectures are often chosen so that expert counts and layer widths divide neatly into that shape.

\subsection{Across racks: pipeline stages}
Pipeline parallelism shards the model by depth: contiguous blocks of layers, called stages, go to different devices or racks \cite{huang2019,narayanan2021}. Only activations cross stage boundaries, a small payload, so pipelining tolerates slower links. Each stage holds only its own slice of the weights.

\subsection{Bubbles in training}
In training, every batch must finish its backward pass and update the weights before the next batch starts. Each step therefore fills and drains the pipeline. With $P$ stages and $M$ microbatches \cite{huang2019},
\begin{equation}
\text{bubble fraction} = \frac{P-1}{M+P-1}.\label{eq:bubble}
\end{equation}
For $P=4$, $M=6$, 12 of 36 device-slots are idle (33\%; Figure~\ref{fig:pipe}a). The fraction shrinks as $M$ grows and grows with $P$, so training wants many microbatches and as few stages as memory allows.

\subsection{Pipelines in decode serving}
\begin{figure}[t]\centering
\includegraphics[width=\textwidth]{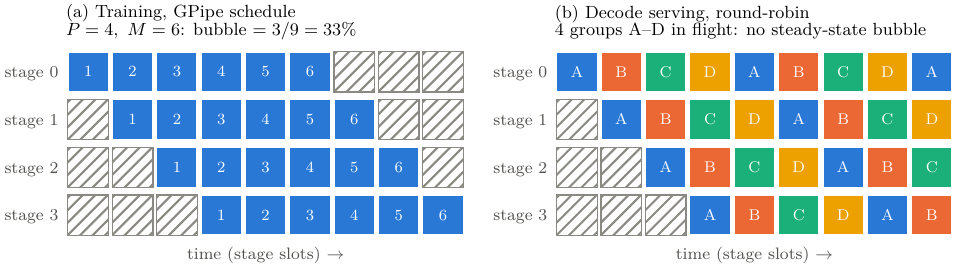}
\caption{Pipeline schedules for $P=4$ stages. (a) Training: the pipeline is flushed every step, so fill and drain leave $(P-1)/(M+P-1)=3/9$ of slots idle (hatched) for $M=6$ microbatches. (b) Decode serving: four independent groups A--D rotate through the stages, so after start-up no stage is idle. The price is latency (each token visits all stages) and four times the concurrency.}\label{fig:pipe}
\end{figure}

Decoding has no weight update between steps, so the flush is unnecessary. If $P$ independent groups of sequences rotate through the stages, every stage is busy in steady state (Figure~\ref{fig:pipe}b); bubbles appear only at start-up, at load changes, or when groups are uneven. The cost moves elsewhere:
\begin{itemize}
\item \textbf{Latency.} Each token of a given sequence passes through all $P$ stages, plus inter-stage transfers, so per-token latency does not improve with $P$.
\item \textbf{Concurrency.} Keeping $P$ stages busy needs $P$ groups in flight, each large enough to amortise its stage's weights. Total concurrency rises to about $P\times B$.
\item \textbf{Memory.} Each device's share of the weights falls by $P$, but its share of the KV cache does not. A device holds $1/P$ of the layers for $P$ times as many sequences. At long context, where KV dominates memory, pipelining therefore buys little capacity \cite{patelpope2026}.
\end{itemize}
In short, pipelining is a way to fit weights, not a way to fit context. The same throughput--latency trade-off reappears in Section~\ref{sec:throughput}, where mixing prefill into decode batches raises utilisation at the cost of latency jitter \cite{agrawal2024}.

\section{A Lifecycle Compute Budget}\label{sec:lifecycle}

\begin{plain}
\plainterms Building a model and using it are paid in the same currency, so both can go in one ledger. Teaching costs about three times as much per word as using, because learning means working backwards through your mistakes as well as forwards. The model's size is a bill you pay twice: once while training, and again on every word anyone ever asks it for. So if you expect the model to be popular, you are better off with a smaller model trained for longer.
\end{plain}

Serving cost cannot be judged apart from training cost, and the inefficiencies of Sections~\ref{sec:roofline}--\ref{sec:parallel} enter both. A useful identity spans the whole lifecycle:
\begin{equation}
C_{\mathrm{total}} = \underbrace{6\,\Nact D_{\mathrm{pt}}\,\eta_{\mathrm{pt}}}_{\text{pretraining}} + \underbrace{c_{\mathrm{RL}}\,\Nact D_{\mathrm{RL}}\,\eta_{\mathrm{RL}}}_{\text{RL post-training},\ c_{\mathrm{RL}}\in[2,6]} + \underbrace{2\,\Nact D_{\mathrm{inf}}\,\eta_{\mathrm{inf}}}_{\text{inference}},\label{eq:lifecycle}
\end{equation}
where $D$ counts tokens in each phase and each $\eta\ge1$ converts ideal FLOP into realised accelerator time ($\eta = 1/\MFU$). A forward pass costs $\approx2\Nact$ per token; a training step adds a backward pass of about twice that, giving $\approx6\Nact$ \cite{kaplan2020}. The first edition applied $\eta$ to RL and inference only; pretraining also runs below peak (an MFU of 40\% means $\eta_{\mathrm{pt}}=2.5$), so each phase now carries its own factor.

\paragraph{Why RL carries a range.} An RL step mixes rollout generation, which is forward-only ($2\Nact$ per token), with policy updates ($6\Nact$ per token). Reasoning-oriented training generates long rollouts for relatively few update tokens \cite{deepseekr1}, so $c_{\mathrm{RL}}$ sits near the low end. Rollouts are also decode-bound, so $\eta_{\mathrm{RL}}$ inherits the inefficiencies of Section~\ref{sec:roofline} and is typically larger than $\eta_{\mathrm{pt}}$.

\paragraph{Closing the ledger.} Equation~\eqref{eq:lifecycle} has three token counts; planning needs assumptions about their ratios. As an illustration only, take $D_{\mathrm{RL}} = 5D_{\mathrm{pt}}$ and $D_{\mathrm{inf}} = D_{\mathrm{pt}}+1.5D_{\mathrm{RL}} = 8.5D_{\mathrm{pt}}$, with $c_{\mathrm{RL}}=3$ and equal $\eta$. The shares of lifecycle compute are then 16\% pretraining, 39\% RL, and 45\% inference. These ratios are scenario parameters, not measurements; public reporting supports only the qualitative claim that RL's share has grown sharply in reasoning models \cite{deepseekr1,snell2024}.

\paragraph{What the ledger cannot do.} The ledger gives the \emph{cost} of a choice of $\Nact$ and $D$. Choosing the compute-optimal $\Nact$ also needs the \emph{benefit}: a loss model such as the Chinchilla fit $L(N,D)$ \cite{hoffmann2022}. Sardana et al.\ \cite{sardana2024} combine the two and show that a developer expecting heavy inference demand should train a smaller model on more tokens than the Chinchilla optimum. Equation~\eqref{eq:tc} explains why: $\Nact$ is paid once in training and again on every one of the $D_{\mathrm{inf}}$ tokens served.

\section{The KV-Cache Bytes-per-Token Ceiling}\label{sec:kvceiling}

\begin{plain}
\plainterms Ask how much memory you may keep per remembered word before hauling it swamps the arithmetic, and the algebra gives a number: about three kilobytes for a 100-billion-parameter model reading a 200,000-word history. Three kilobytes for the entire model, every layer included. It is just the door-to-machinist ratio again, multiplied by how much model you have and divided by how much history you are reading. It is a punishing allowance, and most of what follows is people struggling to live within it.
\end{plain}

Setting $t_{\mathrm{compute}} = t_{\mathrm{KV}}$ in Eqs.~\eqref{eq:tc} and \eqref{eq:tkv} at fixed $B$ gives the largest cache per token that still lets arithmetic, not KV traffic, set the pace:
\begin{equation}
\kappa^\star = \frac{2\Nact}{L\,R_{\mathrm{eff}}}.\label{eq:kstar}
\end{equation}
This is Eq.~\eqref{eq:Lc} solved for $\kappa$ instead of $L$. Below $\kappa^\star$ the arithmetic floor is reachable; above it, KV traffic dominates however large the batch.

\paragraph{Worked example.} For $\Nact=100$\,B, $L=200$\,K, and $R=300$ (bf16 arithmetic, $\MFU=1$):
\begin{equation}
\kappa^\star = \frac{2\times10^{11}}{2\times10^{5}\times300}\approx 3.3~\text{kB per token}.\label{eq:kstar-num}
\end{equation}
The first edition reported 1.7\,kB, which drops the factor of two in Eq.~\eqref{eq:tc}. The 1.7\,kB figure in Pope's lecture \cite{patelpope2026} counts one FLOP per parameter; it also equals the value for fp8 arithmetic ($R\approx600$) under the convention used here. A realistic $\MFU<1$ lowers $R_{\mathrm{eff}}$ and raises $\kappa^\star$ proportionally.

\paragraph{The triple point.} Comparing weight fetch with KV fetch gives a second crossover,
\begin{equation}
L^\ast = \frac{\Wb}{B\,\kappa},\label{eq:Lstar}
\end{equation}
the context at which a batch's KV traffic equals its weight traffic. For a dense model with $\Wb = b\Nact$ and $\kappa=\kappa^\star$, setting $L^\ast = L$ gives $B = bR/2$, which is also $B^\dagger$ at short context (Eq.~\eqref{eq:bmoe} with $S=1$). At that one operating point all three terms are equal. With fp8 weights and $R=300$ it is $B=150$; the first edition's $B\approx250$ came from the halved ceiling. $L^\ast$ reappears in Section~\ref{sec:throughput} as the context at which per-user speed starts to fall.

\section{Attention Variants as KV-Cache Compression}\label{sec:attention}

\begin{plain}
\plainterms Attention seats a few dozen note-takers in the room, each keeping a private record of everything said so far. Thorough, but thirty-two note-takers means thirty-two copies of the meeting in the filing cabinet. So people tried sharing: one record for everybody (cheap, but they lose their individual angles), eight records shared among groups of four (a sensible compromise), or one compressed summary that each note-taker reads through their own lens. A newer idea is to keep full records only in a quarter of the rooms and a fixed-size running summary in the rest. All of these help enormously. Only the last comes close to the allowance, and even it does not get under it.
\end{plain}

Every variant computes $\mathrm{softmax}(QK^\top/\sqrt{d_{\mathrm{head}}})\,V$ \cite{vaswani2017}. What differs is how many distinct key and value heads exist, or how they are stored. Queries are transient, but keys and values must be kept for every past position, so that choice sets $\kappa$ directly.

\begin{table}[h]\centering\small
\caption{KV-cache footprint per token per layer at $d_{\mathrm{model}}=4096$, $H=32$, $d_{\mathrm{head}}=128$, fp16. The factor of two counts $K$ and $V$; MLA caches one latent plus a shared rotary key.}\label{tab:variants}
\begin{tabular}{lcrrrl}
\toprule
Variant & Cached per layer & Elements & kB/token & vs.\ MHA & Ref.\\
\midrule
Multi-head (MHA) & $2Hd_{\mathrm{head}}$ & 8192 & 16.00 & 100.0\% & \cite{vaswani2017}\\
Grouped-query (GQA-8) & $2H_{\mathrm{kv}}d_{\mathrm{head}}$ & 2048 & 4.00 & 25.0\% & \cite{ainslie2023}\\
Latent (MLA, $d_c=512$, $d^R_h=64$) & $d_c+d^R_h$ & 576 & 1.13 & 7.0\% & \cite{deepseekv2}\\
Multi-query (MQA) & $2d_{\mathrm{head}}$ & 256 & 0.50 & 3.1\% & \cite{shazeer2019}\\
\bottomrule
\end{tabular}
\end{table}

\paragraph{Multi-head attention (MHA)} \cite{vaswani2017}. Each of $H$ query heads has its own keys and values: $\kappa = 2\,n_{\mathrm{layers}}Hd_{\mathrm{head}}b$. Maximally expressive, maximally expensive.

\paragraph{Multi-query attention (MQA)} \cite{shazeer2019}. All query heads share one key--value head, shrinking the cache by $H$ (here 32$\times$). Quality degrades, because every head sees the same key--value view.

\paragraph{Grouped-query attention (GQA)} \cite{ainslie2023}. Query heads form $H_{\mathrm{kv}}$ groups, each sharing one key--value head; $H_{\mathrm{kv}}=H$ is MHA and $H_{\mathrm{kv}}=1$ is MQA. Eight groups cut the cache 4$\times$ while keeping most of MHA's quality, and GQA is the most common production choice \cite{llama3,qwen3}.

\paragraph{Multi-head latent attention (MLA)} \cite{deepseekv2}. Rather than fewer heads, MLA caches a low-rank latent $c_{kv}=xW_{\mathrm{down}}\in\mathbb{R}^{d_c}$ plus a small decoupled rotary key of width $d^R_h$, which position encoding requires. The first edition omitted this rotary part. In decode the up-projections are \emph{absorbed} into the query and output projections, so attention runs directly against the latent and per-head keys and values are never materialised \cite{deepseekv2}. MLA keeps near-MHA expressiveness at a cache size between MQA and GQA.

\paragraph{Sliding-window and hybrid designs.} Two further levers change how $\kappa$ grows with $L$ rather than its per-layer size. Sliding-window layers cache only the last $w$ tokens, so their cost stops growing beyond $w$; Gemma~3, for example, interleaves five local layers per global one \cite{gemma3}. Linear-attention and state-space layers keep a fixed-size recurrent state per sequence instead of a cache \cite{yang2025}; hybrids such as Kimi Linear and Kimi K3 use such layers for about three quarters of the depth and full (latent) attention for the rest \cite{kimilinear,kimik3}. A fixed state behaves like a constant per-sequence term, roughly a fixed number of extra cached tokens, so only the full-attention layers scale with $L$.

\subsection{How close do real models come to their own ceiling?}
\begin{figure}[t]\centering
\includegraphics[width=0.88\textwidth]{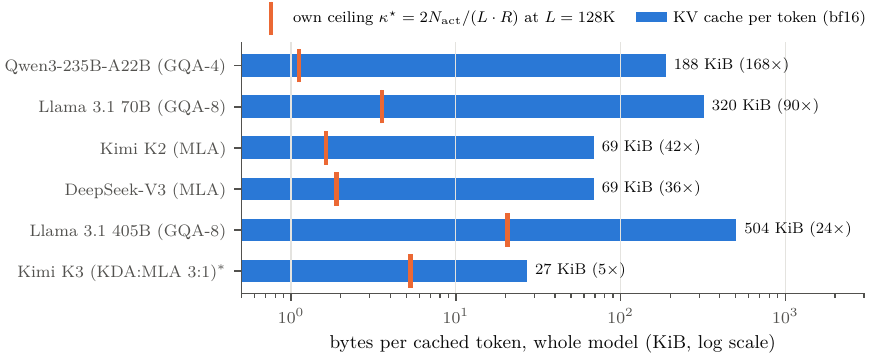}
\caption{Whole-model KV cache per token (bars) against each model's own roofline ceiling (orange ticks) at 128\,K context, log scale. The numbers in brackets give the excess. Full and latent attention exceed their ceilings by 24--168$\times$. The hybrid linear-attention design gets within about 5$\times$. An fp8 cache would halve every excess.}\label{fig:kv}
\end{figure}

Table~\ref{tab:variants} is per layer and uses one hypothetical shape, while Eq.~\eqref{eq:kstar} depends on each model's own $\Nact$. The first edition compared a 64-layer, roughly 13\,B-parameter shape against the ceiling of a 100\,B model, which mixes two different models. Table~\ref{tab:real} and Figure~\ref{fig:kv} compare released architectures with their own ceilings at 128\,K context.

\begin{table}[h]\centering\small
\caption{Whole-model KV cache (bf16) against each model's own ceiling $\kappa^\star$ at $L=128$\,K and $R=300$, and the crossover context $L_c$ of Eq.~\eqref{eq:Lc}, beyond which decode cannot be compute-bound at any batch. Configurations from \cite{llama3,qwen3,deepseekv3,kimik2}. $^\ast$Kimi K3: 24 of 93 layers use latent attention \cite{kimik3}; we assume K2's 576-element latent and ignore the fixed linear-attention state.}\label{tab:real}
\begin{tabular}{llrrrrr}
\toprule
Model & Attention & $\Nact$ & KV (KiB/tok) & $\kappa^\star$ (KiB) & Excess & $L_c$ (tokens)\\
\midrule
Qwen3-235B-A22B & GQA-4, 94 layers & 22\,B & 188 & 1.1 & 168$\times$ & 760\\
Llama 3.1 70B & GQA-8, 80 layers & 70\,B & 320 & 3.6 & 90$\times$ & 1{,}400\\
Kimi K2 & MLA, 61 layers & 32\,B & 69 & 1.6 & 42$\times$ & 3{,}000\\
DeepSeek-V3 & MLA, 61 layers & 37\,B & 69 & 1.9 & 36$\times$ & 3{,}500\\
Llama 3.1 405B & GQA-8, 126 layers & 405\,B & 504 & 20.6 & 24$\times$ & 5{,}200\\
Kimi K3$^\ast$ & KDA\,:\,MLA = 3\,:\,1 & 104\,B & 27 & 5.3 & 5$\times$ & 25{,}000\\
\bottomrule
\end{tabular}
\end{table}

The conclusion is worth stating plainly. No released full-attention or latent-attention model reaches its ceiling at long context; long-context decoding is bandwidth-bound in practice, and $\kappa$ sets how severely. Three refinements on the first edition follow. First, the gap is 24--170$\times$ rather than ``one to three orders of magnitude''. Second, per-model ceilings reward large $\Nact$: Llama 3.1 405B has the biggest cache yet the second-smallest excess, because its arithmetic per token is also large. Third, hybrid designs that remove most full-attention layers attack the problem more effectively than any per-layer compression, moving $L_c$ from a few thousand tokens to tens of thousands.

\paragraph{Why the variants exist.} They are the available levers on $\kappa$, and so on every KV-dependent quantity in this note: per-token cost (Eq.~\eqref{eq:cost}), the crossovers $L_c$ and $L^\ast$ (Eqs.~\eqref{eq:Lc}, \eqref{eq:Lstar}), capacity (Eq.~\eqref{eq:bmax}), and throughput decay (Eq.~\eqref{eq:tps}). Complementary levers act on the same term without changing the architecture: cache quantisation, paged allocation \cite{kwon2023}, heterogeneity-aware placement \cite{zhang2025}, and token eviction \cite{liu2023}.

\section{Inverting the Framework: Model Size from API Prices}\label{sec:inversion}

\begin{plain}
\plainterms Because the unavoidable cost of a word is set by how much of the model fires to produce it, the price on the menu says something about the size of the kitchen. The obvious approach---work out the hardware cost from first principles and divide---fails badly, and you can prove it by trying it on models whose size is public: it overshoots by up to twelvefold. It fails because you must guess how efficiently the hardware is used, and the guess is wrong. So stop guessing: take a model whose size is published, measure its price per parameter, and scale. Then remember what the menu is: a commercial decision. Prices fell by a fifth to a third in three months on several models whose kitchens did not visibly change.
\end{plain}

The arithmetic floor of Eq.~\eqref{eq:floor} is proportional to $\Nact$ whenever contexts are short. If a provider prices at marginal cost plus a margin, prices carry information about $\Nact$. This section attempts the inversion, shows that the direct approach fails, and repairs it.

\subsection{Reference prices}
\begin{table}[h]\centering\small
\caption{Published standard-tier API prices, USD per million tokens, as of 11 November 2026 \cite{anthropicpricing,openaipricing,kimik3}. The right-hand column gives the first edition's August 2026 prices for the preceding model in the same tier. All Claude and OpenAI models listed price output at 5$\times$ input.}\label{tab:prices}
\begin{tabular}{lrrl}
\toprule
Model & Input & Output & August 2026 (predecessor)\\
\midrule
GPT-6 Astra & 10.00 & 50.00 & ---\\
Claude Fable 5.2 & 8.00 & 40.00 & Fable 5: 10 / 50\\
Claude Opus 5.5 & 4.00 & 20.00 & Opus 5: 5 / 25\\
GPT-5.6 Sol (promotional, to 30 Nov) & 4.00 & 20.00 & 5 / 30\\
Claude Sonnet 5.5 & 2.00 & 10.00 & Sonnet 5: 3 / 15 (now 2 / 10)\\
GPT-6.1 Sol & 2.00 & 10.00 & ---\\
Claude Haiku 5.5 ($\le$100\,K prompt) & 0.10 & 0.50 & ---\\
Claude Haiku 5.5 ($>$100\,K prompt) & 0.50 & 2.50 & ---\\
\midrule
Kimi K3 (anchor; Moonshot list price) & 3.00 & 15.00 & 3 / 15\\
\bottomrule
\end{tabular}
\end{table}

Claude Sonnet 5's ``introductory'' \$2/\$10 rate, which the first edition expected to rise to \$3/\$15 on 1 September 2026, became the standard price instead \cite{anthropicpricing}. That single decision moves the inferred size of the model by a third, a useful reminder of what prices measure.

\subsection{Method A: direct roofline inversion, and why it fails}
Suppose output is priced at marginal compute cost times a margin $m$, with $c_{\mathrm{GPU\text{-}s}}$ the accelerator cost per second. Then $\Pout/10^6$ dollars per token equals $2\Nact c_{\mathrm{GPU\text{-}s}}m/(\FL\cdot\MFU)$, which inverts to
\begin{equation}
\Nact = \frac{\Pout}{10^6}\cdot\frac{\FL_{\mathrm{peak}}\cdot\MFU}{2\,c_{\mathrm{GPU\text{-}s}}\,m},\label{eq:methodA}
\end{equation}
With $\MFU=0.35$, $m=3$, and \$2.50 per GPU-hour on H100s, the slope is 83\,B active parameters per dollar of output price, which assigns hundreds of billions to trillions of active parameters to every model in Table~\ref{tab:prices}. Backtesting against models with published specifications shows the failure.

\begin{table}[h]\centering\small
\caption{Method A backtested on models with disclosed active-parameter counts \cite{kimik3,kimik2,deepseekv3}. DeepSeek-V3 uses its launch list price.}\label{tab:backtest}
\begin{tabular}{lrrrr}
\toprule
Model & True $\Nact$ & Output \$/Mtok & Method A & Error\\
\midrule
Kimi K3 & 104\,B & 15.00 & 1.25\,T & 12.0$\times$\\
Kimi K2 & 32\,B & 2.50 & 208\,B & 6.5$\times$\\
DeepSeek-V3 & 37\,B & 1.10 & 91\,B & 2.5$\times$\\
\bottomrule
\end{tabular}
\end{table}

Every assumption errs in the same direction. Decode MFU at realistic operating points is well below training MFU, because decode is bandwidth-bound (Section~\ref{sec:roofline}); fleets are provisioned for peak load and idle otherwise; and frontier margins exceed 3$\times$. Each correction lowers the estimate, so together they inflate Method A by about an order of magnitude. The error also grows with capability tier, consistent with larger margins at the frontier.

\subsection{Method B: calibration against an open-weight anchor}
The repair is to stop estimating the unobservables and measure their combined effect. Take an anchor with published $\Nact$ and public price, and define the price per active parameter
\begin{equation}
k \equiv \frac{P^{\mathrm{anchor}}_{\mathrm{out}}}{N^{\mathrm{anchor}}_{\mathrm{act}}}\quad[\$/\text{Mtok per billion active parameters}],\label{eq:k}
\end{equation}
so that
\begin{equation}
\boxed{\;\Nact\approx\frac{\Pout}{k}=N^{\mathrm{anchor}}_{\mathrm{act}}\cdot\frac{\Pout}{P^{\mathrm{anchor}}_{\mathrm{out}}},\qquad \Ntot\approx S\cdot\Nact.\;}\label{eq:methodB}
\end{equation}
MFU, margin, and fleet utilisation are folded into the single measured constant $k$. The method assumes the target shares the anchor's values of all three.

\begin{table}[h]\centering\small
\caption{Calibration anchors. Sparsity ratios cluster at 18--31$\times$, far above earlier sparse models such as Mixtral 8$\times$7B ($\approx$3.6$\times$) \cite{jiang2024}.}\label{tab:anchors}
\begin{tabular}{lrrrrrl}
\toprule
Anchor & $\Nact$ & $\Ntot$ & Output \$/Mtok & $k$ & $S$ & Ref.\\
\midrule
Kimi K3 & 104\,B & 2.80\,T & 15.00 & 0.144 & 27$\times$ & \cite{kimik3}\\
Kimi K2 & 32\,B & 1.00\,T & 2.50 & 0.078 & 31$\times$ & \cite{kimik2}\\
DeepSeek-V3 & 37\,B & 671\,B & 1.10 & 0.030 & 18$\times$ & \cite{deepseekv3}\\
\bottomrule
\end{tabular}
\end{table}

Kimi K3 is the natural anchor for frontier models: it is in the same capability tier, recent, and priced like the mid-tier closed models. DeepSeek-V3's lower slope reflects pricing widely believed to sit near marginal cost; used as the anchor it would give the largest size estimates, so it is best read as an upper bound on $\Nact$, not a central value. Two features of K3 bias its $k$ low and therefore every estimate high. Its experts are served in MXFP4, half the bytes of fp8 \cite{kimik3}. And three quarters of its layers use linear attention (Table~\ref{tab:real}), which makes long contexts cheap. A closed model served in fp8 with full attention costs more per active parameter, so Method B overstates its size.

\begin{figure}[t]\centering
\includegraphics[width=0.9\textwidth]{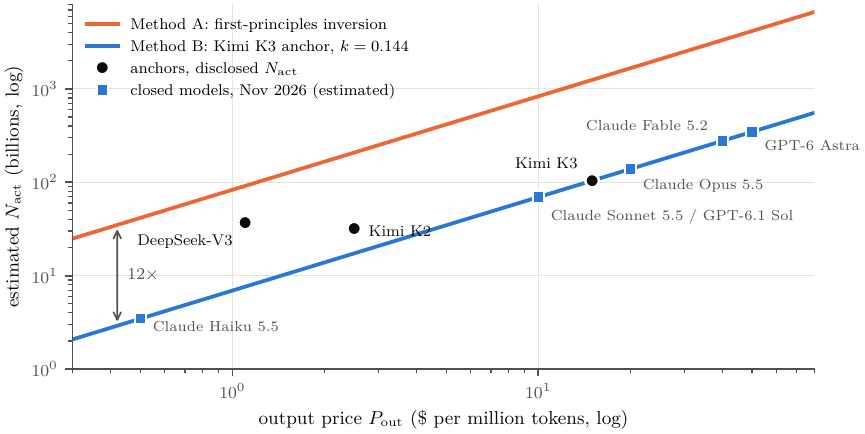}
\caption{Method A and Method B on log--log axes. Both are linear in $\Pout$, so they are parallel lines differing by one multiplicative constant (12$\times$). Circles are anchors with disclosed $\Nact$; only Kimi K3 lies on the Method B line by construction, while K2 and V3 sit 2--5$\times$ above it. That spread is the residual uncertainty of Section~\ref{sec:limits}. Squares are November 2026 estimates for closed models (Table~\ref{tab:estimates}). Models at the same price receive the same estimate by construction.}\label{fig:inversion}
\end{figure}

\subsection{Results}
\begin{table}[h]\centering\small
\setlength{\tabcolsep}{4.5pt}\caption{Estimated sizes, calibrated on Kimi K3 ($k=0.144$), at 11 November 2026 prices. Sparsity ranges are assumptions bracketing the anchors of Table~\ref{tab:anchors}, wider for flagships. Weight footprints assume fp8 (one byte per parameter); fp4 halves them. The last column gives the first edition's August estimate for the tier's predecessor.}\label{tab:estimates}
\begin{tabular}{lrrrrr}
\toprule
Model & \$/Mtok out & $\Nact$ & $S$ assumed & $\Ntot$ (= TB at fp8) & August 2026\\
\midrule
GPT-6 Astra & 50.00 & $\sim$350\,B & 20--32$\times$ & 6.9--11\,T & ---\\
Claude Fable 5.2 & 40.00 & $\sim$280\,B & 20--32$\times$ & 5.5--8.9\,T & 350\,B (Fable 5)\\
Claude Opus 5.5 & 20.00 & $\sim$140\,B & 12--24$\times$ & 1.7--3.3\,T & 175\,B (Opus 5)\\
GPT-5.6 Sol (promo) & 20.00 & $\sim$140\,B & 20--32$\times$ & 2.8--4.4\,T & 210\,B\\
Claude Sonnet 5.5 & 10.00 & $\sim$70\,B & 12--24$\times$ & 0.8--1.7\,T & 105\,B (Sonnet 5)\\
GPT-6.1 Sol & 10.00 & $\sim$70\,B & 12--24$\times$ & 0.8--1.7\,T & ---\\
Claude Haiku 5.5$^\dagger$ & 0.50 & $\sim$3.5\,B & 12--24$\times$ & 40--80\,B & ---\\
\bottomrule
\multicolumn{6}{l}{\footnotesize $^\dagger$A 30$\times$ extrapolation below the anchor's price; treat as indicative only.}
\end{tabular}
\end{table}

\paragraph{Reading the movement.} Between August and November the estimates for three Claude tiers fell by 20--33\%, solely because prices fell. Nothing public indicates the models shrank by that much. Over months, falling hardware cost and competition move $k$ itself, so an anchor must be priced at the same time as its targets.

\paragraph{Feasibility check.} The weights must fit a plausible serving domain:
\begin{equation}
\frac{\Ntot\cdot b}{\text{HBM per scale-up domain}}\lesssim 1~\text{to a few}.\label{eq:feas}
\end{equation}
Against an 8$\times$192\,GB node (1.54\,TB), Opus 5.5 at 1.7--3.3\,TB needs about 1--2 nodes. The first edition's figure of 3.5 nodes for 3\,TB was an arithmetic slip; the correct figure is 2. The largest estimates, about 11\,TB at fp8, fit inside one GB300 NVL72 rack (20.7\,TB) with room for KV cache, or one GB200 NVL72 (13.4\,TB) with little to spare. So the upper bands are not implausible, as the first edition suggested; they match the rack-scale MoE layouts of Section~\ref{sec:parallel}. Capacity left for KV after the weights then sets $B_{\max}$ through Eq.~\eqref{eq:bmax}.

\subsection{Cross-check: the output-to-input price ratio}
Every Claude and OpenAI model in Table~\ref{tab:prices} prices output at exactly 5$\times$ input, across a 100-fold range of absolute prices. The direction follows from Section~\ref{sec:roofline}. Prefill processes the whole prompt in large matrix multiplications at high MFU, while decode emits one token per sequence per step at low MFU. Pope estimates decode MFU at about a fifth of prefill MFU \cite{patelpope2026}. The first edition called the ratio a ``direct measurement'' of that gap and said decode is bandwidth-bound ``unless heavily batched''. Both overstate it. Batching amortises only the weight fetch, not the per-sequence KV traffic (Eq.~\eqref{eq:cost}), and a ratio held identical across model sizes, providers, and price cuts is a pricing convention consistent with the physics, not an independent measurement of it. Disaggregated serving, which runs prefill and decode on separate pools \cite{zhong2024}, makes the two costs separately visible to the operator but not to the buyer.

\subsection{Three further price observables}\label{sec:observables}
\paragraph{Cache hits.} Reading a cached prompt prefix costs 0.1$\times$ the base input price on most Claude models, 0.05$\times$ on Opus and Sonnet 5.5, and 0.025$\times$ on Fable 5.2 \cite{anthropicpricing}. A cache hit skips the $2\Nact L$ prefill arithmetic but still stores and reloads the KV cache. Pope reads the 10$\times$ discount as loading KV from memory being much cheaper than recomputing it \cite{patelpope2026}. The deeper discounts on the newest models suggest either cheaper cache storage or a deliberate subsidy of agent workloads, which reuse long prefixes heavily.

\paragraph{Long-context surcharges.} Equation~\eqref{eq:cost} predicts that marginal cost per token rises linearly with $L$ once KV traffic dominates, and that capacity (Eq.~\eqref{eq:bmax}) shrinks the batch. Pope used Gemini's surcharge above 200\,K tokens to illustrate exactly this \cite{patelpope2026}. Current Claude pricing gives two contrasting data points. Claude models from 4.6 onward, other than Haiku 5.5, bill a 900\,K-token request at the same per-token rate as a 9\,K-token one \cite{anthropicpricing}. Haiku 5.5, the smallest model, charges 5$\times$ for both input and output once the prompt exceeds 100\,K tokens. This pattern is consistent with Eq.~\eqref{eq:Lc}: a small $\Nact$ means a small $L_c$, so KV traffic and capacity dominate a small model's cost at a shorter context. Flat pricing for larger models implies either averaging across a workload mix or architectural reductions in $\kappa$. Prices alone cannot tell these apart.

\paragraph{Fast-mode premiums.} Anthropic offers a ``fast mode'' on Fable 5.2 and Opus 5.5 at 2$\times$ the standard price; OpenAI offers ``Fast'' at about 2$\times$ and ``Ultrafast'' at about 6$\times$ for its top models \cite{anthropicpricing,openaipricing}. Figure~\ref{fig:roofline}(b) gives one reading: in the weight-bound region, halving the batch roughly doubles the cost per token and shortens each step. A price tier that buys speed at a multiple of standard price is therefore consistent with serving the same weights at a smaller batch. Providers may instead use other hardware, more parallelism, or speculative decoding \cite{leviathan2023}, so this is an interpretation, not an inference.

\paragraph{A note on tokenizers.} Claude models from 4.7 onward use a tokenizer that produces about 30\% more tokens for the same text \cite{anthropicpricing}. Per-token inversion is unaffected, because each token is one forward pass either way. But comparisons of price per word, or of ``tokens per second'', across providers must correct for tokenizer differences of this size.

\subsection{Limitations}\label{sec:limits}
These estimates are order-of-magnitude brackets, not measurements. A sweep over plausible MFU and margin spans a factor of eight, and the anchors disagree by 4.8$\times$ in $k$ (Table~\ref{tab:anchors}). Specific distortions:
\begin{itemize}
\item \textbf{Price is a decision.} Same-price models get the same estimate by construction (Figure~\ref{fig:inversion}), and the method cannot separate a smaller model at a higher margin from a larger one at a lower margin.
\item \textbf{Anchor serving economics.} K3's fp4 weights and hybrid attention bias $k$ low and the estimates high.
\item \textbf{Hidden tokens.} Reasoning models bill thinking tokens, so revenue per visible token exceeds the list price (Section~\ref{sec:effort}).
\item \textbf{Training recovery.} Frontier laboratories recoup the first two terms of Eq.~\eqref{eq:lifecycle} through inference margin; Table~\ref{tab:backtest} suggests the margin grows with tier.
\item \textbf{Hardware.} Equation~\eqref{eq:methodB} assumes comparable hardware and occupancy. Where a provider runs custom silicon (TPUs, Trainium), the bias has unknown sign.
\item \textbf{Extrapolation.} Estimates far from the anchor's price, such as Haiku 5.5, rest on linearity over a 30$\times$ range that no anchor tests.
\end{itemize}

\section{Measuring Throughput Correctly}\label{sec:throughput}

\begin{plain}
\plainterms ``Tokens per second'' sounds like a property of the model, the way horsepower is a property of an engine. It is not. Generation slows as the conversation lengthens, because every new word means re-reading everything already said; a long answer starts brisk and ends sluggish. And the speed for one user and the speed for the whole machine move in opposite directions as you add users. Before believing any quoted speed, ask which one is meant, at what context length, and with how many users sharing the machine.
\end{plain}

Sections~\ref{sec:roofline}--\ref{sec:inversion} treated cost. We now turn to the quantity most often quoted and least often specified.

\subsection{Tokens per second is a function, not a scalar}
Serving benchmarks \cite{reddi2020} separate:
\begin{itemize}
\item \textbf{TTFT}, time to first token: prefill latency, set by prompt length.
\item \textbf{TPOT} or \textbf{ITL}, time per output token: the decode steady state. Per-user speed is $1/\mathrm{TPOT}$.
\item \textbf{Aggregate throughput}: tokens per second over all concurrent requests, which governs economics.
\item \textbf{End-to-end latency} $=\mathrm{TTFT}+\mathrm{TPOT}\times n_{\mathrm{out}}$.
\end{itemize}
Per-user and aggregate throughput move in opposite directions as $B$ rises (Figure~\ref{fig:roofline}). A claim of ``500 tokens per second'' may describe one user at $B=1$ or a whole node at $B=512$.

\subsection{Context-length dependence}
\begin{figure}[t]\centering
\includegraphics[width=0.75\textwidth]{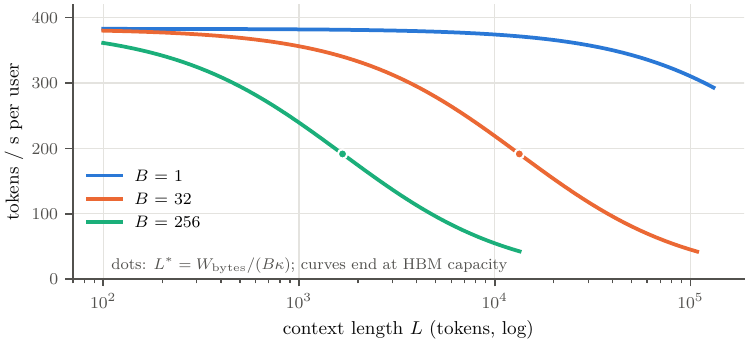}
\caption{Per-user decode speed against context length, Eq.~\eqref{eq:tps}, for the worked example of Section~\ref{sec:roofline} at three batch sizes. Dots mark $L^\ast$, where KV traffic equals weight traffic and speed has fallen to half its short-context value. Curves end where the batch no longer fits in memory. At $B=1$, $L^\ast\approx$ 430\,K lies beyond the plotted range.}\label{fig:tps}
\end{figure}

From Eq.~\eqref{eq:step}, per-user decode speed is
\begin{equation}
\frac{\text{tokens}}{\text{second}} = \frac{1}{t_{\mathrm{step}}} \approx \frac{\BW}{\Wb + B\,L\,\kappa}\qquad(\text{memory-bound}).\label{eq:tps}
\end{equation}
For $L\ll L^\ast$ (Eq.~\eqref{eq:Lstar}) the weight term dominates and speed hardly depends on context; for $L\gg L^\ast$ it falls as $1/L$ (Figure~\ref{fig:tps}). Larger batches reach the decline sooner, since $L^\ast\propto 1/B$. Speed is therefore not constant even within one generation: KV traffic grows with every token, so a figure averaged over a long generation averages over a moving bottleneck.

TTFT has its own dependence. Prefill costs $\approx2\Nact L$ FLOP in the linear layers plus $\approx 2\,n_{\mathrm{layers}}\,d_{\mathrm{attn}}L^2$ for causal attention. The quadratic term overtakes the linear one near $L\approx\Nact/(n_{\mathrm{layers}}d_{\mathrm{attn}})$, about 100\,K tokens for a 70\,B model with $d_{\mathrm{attn}}=8192$ over 80 layers. Below that, TTFT grows roughly linearly; well above it, quadratically \cite{dao2022}.

\subsection{Methodology and pitfalls}
Sound practice fixes an input/output length pair (ISL/OSL) and reports several operating points, e.g.\ 1K/1K, 8K/1K, and 128K/2K. Without that pair a throughput number cannot be interpreted. Results should be given as percentiles (p50, p95, p99), because users perceive the tail \cite{reddi2020}. Recurring traps:
\begin{itemize}
\item \textbf{Chunks are not tokens.} Streamed chunks may carry several tokens or partial UTF-8 sequences; count with the tokenizer, and note that tokenizers differ by tens of percent between providers.
\item \textbf{Prefix caching} can cut TTFT by an order of magnitude on a repeated prompt \cite{kwon2023,zheng2024}. Separate cold and warm cache states, or you are measuring the cache.
\item \textbf{Load-generator shape.} Closed-loop (fixed concurrency) and open-loop (Poisson arrivals) harnesses give different tails at equal nominal throughput.
\item \textbf{Speculative decoding} \cite{leviathan2023} makes ITL bursty: several tokens land at once when a draft is accepted, so the mean hides a lumpy distribution.
\item \textbf{Chunked prefill} \cite{agrawal2024} mixes other requests' prefill into your decode batch, adding jitter unrelated to your request.
\item \textbf{Service tier.} Fast and standard tiers of the same model run at different operating points (Section~\ref{sec:observables}); state which was measured.
\item \textbf{Hidden thinking tokens} make user-visible speed fall well below the model's true generation rate.
\end{itemize}

\section{Reasoning Effort Is Not an Architectural Control}\label{sec:effort}

\begin{plain}
\plainterms When you turn a model up to ``high effort'', nothing inside it changes---same weights, same wiring. It is simply allowed, and has been trained, to work longer before and while answering, much as a student told to show their work fills more of the page without becoming cleverer. You are buying more words, not a bigger model. And thinking longer makes the conversation longer, and longer conversations are slower per word, so each extra thought costs a little more than the last.
\end{plain}

Current APIs expose an effort setting. Anthropic's has five levels---\texttt{low}, \texttt{medium}, \texttt{high}, \texttt{xhigh}, and \texttt{max}---with \texttt{high} the default on most models and \texttt{medium} on Opus 5.5 and Haiku 5.5 \cite{anthropiceffort}. OpenAI's GPT-5.6 Sol accepts \texttt{none}, \texttt{low}, \texttt{medium}, \texttt{high}, \texttt{xhigh}, and \texttt{max} \cite{openaigpt56}. What changes between levels is nothing architectural: weights, layer count, attention pattern, and $\Nact$ are identical. In Eq.~\eqref{eq:lifecycle}, effort changes $D_{\mathrm{inf}}$, not $\Nact$.

Two mechanisms implement it.

\paragraph{Explicit token budgets.} The simplest control maps a level to a cap on reasoning tokens. Budget forcing \cite{muennighoff2025} prolongs reasoning by appending a continuation token or truncates it by injecting the end-of-thinking delimiter, a decode-time edit with no model change. Some routing services translate effort levels into a numeric budget for providers that accept one. OpenRouter, for example, documents
\begin{equation}
\texttt{budget\_tokens}=\max\!\big(\min(\texttt{max\_tokens}\times r,\;128{,}000),\;1{,}024\big),\label{eq:budget}
\end{equation}
with $r=0.95$ (\texttt{max}, \texttt{xhigh}), 0.8 (\texttt{high}), 0.5 (\texttt{medium}), 0.2 (\texttt{low}), and 0.1 (\texttt{minimal}) \cite{openrouter}. The first edition attributed this formula to Anthropic's documentation; it is OpenRouter's translation layer, not Anthropic's definition of effort.

\paragraph{Learned conditioning.} Anthropic's effort is explicitly \emph{not} a budget. Its documentation describes effort as a behavioural signal rather than a strict token budget that governs \emph{all} output tokens---text, tool calls, and thinking---and notes that at low effort the model still reasons on hard problems, only less \cite{anthropiceffort}. That behaviour cannot come from truncation; it must be learned. The most plausible mechanism, though not one vendors document, is that the effort signal is present during RL post-training, so the policy learns to plan work that fits the requested level. The investment then sits upstream, in the $D_{\mathrm{RL}}$ term of Eq.~\eqref{eq:lifecycle}.

\paragraph{Consequences.} The token swing between levels can be an order of magnitude for the same prompt, but it is entirely in $D_{\mathrm{inf}}$: cost is $2\Nact D_{\mathrm{inf}}\eta_{\mathrm{inf}}$ and only the token count moves. Effort also interacts badly with Section~\ref{sec:throughput}. Long traces grow $L$, which pushes decoding past $L^\ast$ and $L_c$ and shrinks $B_{\max}$, so high effort costs more tokens \emph{and} makes each later token slower and dearer. This is the inference-time counterpart of the trade-off studied by Snell et al.\ \cite{snell2024}, who weigh compute spent on longer reasoning against compute spent on a larger model.

\paragraph{Two contrasts.} Genuinely architectural adaptive compute exists and differs in kind: recurrent-depth transformers \cite{geiping2025}, mixture-of-depths \cite{raposo2024}, and early-exit models vary FLOP per token by changing effective depth, altering the $2\Nact$ coefficient of Eq.~\eqref{eq:tc}. Effort settings do the reverse: fixed FLOP per token, variable token count. Fast-mode tiers (Section~\ref{sec:observables}) are a third kind of control: same model, same tokens, a different serving operating point. Effort moves $D_{\mathrm{inf}}$; fast mode moves $B$; neither moves $\Nact$.

\section{Summary}\label{sec:summary}

\begin{plain}
\plainterms If you keep one thing, keep this: the machine calculates far faster than it fetches, so nearly every decision in serving a model amounts to fetching less, or reusing what you already fetched. Serving many people at once lets them share the cost of fetching the weights, which is why it is done. Each person's conversation cannot be shared, which is why long context stays expensive, and why memory size, not speed, often sets the limit. And because the arithmetic runs backwards as well as forwards, a published price says roughly how big a model is---as long as you remember that the price is also a business decision.
\end{plain}

\begin{keybox}\small
\renewcommand{\arraystretch}{1.55}
\begin{tabular}{@{}p{0.27\linewidth}@{\hspace{6pt}}p{0.68\linewidth}@{}}
Step time & $t_{\mathrm{step}}\approx\max\{(\Wb+BL\kappa)/\BW,\;2B\Nact/(\FL\cdot\MFU)\}$\\
Cost floor & $\lim_{B\to\infty} t_{\mathrm{step}}/B=\max\{L\kappa/\BW,\;2\Nact/(\FL\cdot\MFU)\}$\\
Critical batch & $B^\dagger=\dfrac{\Wb/\BW}{2\Nact/(\FL\cdot\MFU)-L\kappa/\BW}$\\
Sparse-model rule & $B^\dagger\to(bR/2)\,S\approx300\,S$ at short context\\
Compute-bound only if & $L<L_c=2\Nact/(R_{\mathrm{eff}}\,\kappa)$\\
Capacity & $B_{\max}=(\mathrm{HBM}-\Wb)/(L\kappa)$\\
KV ceiling & $\kappa^\star=2\Nact/(L\,R_{\mathrm{eff}})\approx3.3$\,kB at 100\,B, 200\,K; exceeded 24--170$\times$ by full and latent attention, $\approx5\times$ by a 3:1 hybrid\\
Weight/KV crossover & $L^\ast=\Wb/(B\kappa)$\\
Training bubble & $(P-1)/(M+P-1)$; absent in steady-state decode, which pays in latency and $P\times$ concurrency\\
Lifecycle & $C=6\Nact D_{\mathrm{pt}}\eta_{\mathrm{pt}}+c_{\mathrm{RL}}\Nact D_{\mathrm{RL}}\eta_{\mathrm{RL}}+2\Nact D_{\mathrm{inf}}\eta_{\mathrm{inf}}$\\
Size from price & $\Nact\approx N^{\mathrm{anchor}}_{\mathrm{act}}\,\Pout/P^{\mathrm{anchor}}_{\mathrm{out}}$,\quad $\Ntot\approx S\,\Nact$\\
\end{tabular}
\end{keybox}

Three themes recur. First, the ridge point of about 300 FLOP per byte makes memory movement, not arithmetic, the default constraint; most optimisation is an escape from bandwidth limits, and at long context the escape is partial at best (Figure~\ref{fig:kv}). Second, batching is the only mechanism that amortises fixed cost, but it amortises only the weights; KV cost per token is batch-invariant, and capacity caps the batch, which is why long context needs architectural change---increasingly hybrid attention---rather than better scheduling. Third, the relations run in both directions: from architecture one predicts cost, and from cost one infers architecture, within the wide uncertainty that unobservable margins and utilisation introduce.

\paragraph{Future work in this series.} The prefill side deserves the same treatment: its $O(L^2)$ attention term makes long-prompt economics differ in kind from long-generation economics, and input, cache, and long-context prices are partly independent observables. Second, the anchor disagreement in Table~\ref{tab:anchors} is data. With enough open-weight models priced by enough providers at the same date, $k$ could be regressed rather than assumed, turning Section~\ref{sec:inversion} from an order-of-magnitude estimate into a calibrated measurement with error bars.

\section*{Acknowledgments}
The framework follows Reiner Pope's exposition, both in the MLSys paper on scaling Transformer inference \cite{pope2023} and in the blackboard lecture with Dwarkesh Patel \cite{patelpope2026}, from which several derivations in Sections~\ref{sec:roofline}--\ref{sec:inversion} are drawn. Errors of transcription, arithmetic, or interpretation are the author's own.

\appendix
\section{Changes from the First Edition}\label{app:errata}
\begin{note}
\textbf{Corrections} (results that were wrong in the August 2026 edition)
\begin{enumerate}[leftmargin=*]
\item \textbf{KV ceiling off by two.} Eq.~(11) of the first edition dropped the factor of two from the $2\Nact$ FLOP count it used everywhere else. The ceiling is 3.3\,kB, not 1.7\,kB, at 100\,B active and 200\,K context (Eq.~\eqref{eq:kstar-num}); the implied batch at the triple point is 150, not 250.
\item \textbf{Cost floor.} The summary gave the limit of $t_{\mathrm{step}}/B$ as the arithmetic term alone. It is the larger of the KV and arithmetic terms (Eq.~\eqref{eq:floor}). The first edition's figure showed compute bottoming at $B^\dagger$ and then rising per token, which is impossible for a term constant in $B$.
\item \textbf{Figure 1.} Legend colours did not match the curves, and panel (a) drew the arithmetic term as flat in the memory-bound region. Arithmetic time is linear in $B$ from the origin; it is the \emph{step} time that is flat there. The figure is redrawn from Eqs.~\eqref{eq:step} and \eqref{eq:cost} with a concrete configuration.
\item \textbf{Existence of $B^\dagger$.} The first edition implied that every workload has a compute-bound regime. Beyond $L_c$ (Eq.~\eqref{eq:Lc}) none exists; for typical models $L_c$ is only a few thousand tokens.
\item \textbf{Figure 3.} Bar labels printed $\log_{10}$ values (3.01, 2.41, \ldots) instead of kB, the MHA bar was missing, and the ceiling was labelled 0.3. The comparison also set a roughly 13\,B shape against a 100\,B ceiling. It is replaced by six real models against their own ceilings.
\item \textbf{MLA footprint.} MLA caches a 64-element rotary key besides the 512-element latent: 1.13\,kB per layer (7.0\%), not 1.00\,kB. In decode, up-projections are absorbed rather than applied to reconstruct $K$ and $V$.
\item \textbf{Feasibility check.} 3\,TB of fp8 weights need 2 nodes of 8$\times$192\,GB, not 3.5; 11\,TB needs about 7, not 10. Rack-scale domains of 13--21\,TB make the upper estimates feasible rather than strained.
\item \textbf{Effort formula.} The $\texttt{budget\_tokens}$ mapping was attributed to Anthropic. It is OpenRouter's \cite{openrouter}. Anthropic's effort has no \texttt{minimal} level, governs all output tokens, and is a behavioural signal \cite{anthropiceffort}.
\item \textbf{Output/input ratio.} The text claimed decode is bandwidth-bound ``unless heavily batched'' and called the 5$\times$ ratio a direct measurement. Batching does not remove KV traffic, and a ratio fixed across all tiers is a pricing convention.
\item \textbf{Lifecycle ledger.} Pretraining now carries its own inefficiency factor, and the claim that closure relations allow a compute-optimal split to be ``solved for'' is removed: that also needs a loss model.
\item \textbf{Pipeline bubbles.} The bubble formula is a training result. In steady-state decode serving the bubble vanishes; its cost reappears as latency, concurrency, and unchanged per-device KV memory.
\item \textbf{Figure 4 caption.} Only Kimi K3 sits on the Method B line by construction, not all three anchors; Kimi K3 was drawn with the wrong marker.
\item \textbf{References.} Jenga's authors are Zhang et al., not ``R.~Gong et al.'' \cite{zhang2025}; the Kimi K2 entry now cites its technical report \cite{kimik2}; the Pope--Patel entry is filed under the host.
\end{enumerate}
\textbf{Updates} (facts that changed after August 2026): all prices (Table~\ref{tab:prices}); Sonnet 5's introductory price became standard; new models (Fable 5.2, Opus 5.5, Sonnet 5.5, Haiku 5.5, GPT-6 Astra, GPT-6.1 Sol); Claude long-context, cache, fast-mode, and tokenizer terms; effort levels.

\smallskip
\textbf{Additions:} MoE weight-fetch term and the $300\,S$ rule (Eq.~\eqref{eq:bmoe}); hardware table (Table~\ref{tab:hw}); capacity limit (Eq.~\eqref{eq:bmax}); attention FLOPs in decode and prefill; tensor and expert parallelism; decode-time pipelining (Figure~\ref{fig:pipe}b); sliding-window and hybrid attention; real-model ceilings (Table~\ref{tab:real}); anchor bias from fp4 and hybrid attention; three price observables (Section~\ref{sec:observables}); throughput figure (Figure~\ref{fig:tps}); service tier as a measurement pitfall.
\end{note}

\section{Reproducibility}\label{app:repro}
Every figure and every derived number in Tables~\ref{tab:real}, \ref{tab:backtest}, and \ref{tab:estimates} is computed by one Python script, \texttt{figs.py}, provided as an ancillary file with the arXiv submission (\texttt{anc/figs.py}). Its inputs---hardware peaks, model configurations, prices, and the \$2.50 per GPU-hour rate---are listed at the top of the file, so any figure can be re-run under different assumptions. The worked configuration is: 8$\times$H100, 15.8\,PFLOP/s fp8 and 26.8\,TB/s in aggregate, 640\,GB HBM, a dense 70\,B model with fp8 weights and an fp8 GQA-8 cache over 80 layers ($\kappa=163{,}840$\,bytes), and $\MFU=1$.

\section{Notation}\label{app:notation}
\begin{center}\small
\begin{tabular}{>{\raggedright\arraybackslash}p{0.28\linewidth}>{\raggedright\arraybackslash}p{0.46\linewidth}l}
\toprule
Symbol & Meaning & First use\\
\midrule
$\Nact,\ \Ntot$ & active / total parameters & Sec.~\ref{sec:roofline}\\
$S$ & MoE sparsity $\Ntot/\Nact$ & Eq.~\eqref{eq:bmoe}\\
$E,\ k$ & experts per layer, experts routed per token & Sec.~\ref{sec:roofline}\\
$b$ & bytes stored per weight & Eq.~\eqref{eq:tw}\\
$B$ & batch size (concurrent sequences) & Eq.~\eqref{eq:tkv}\\
$B^\dagger,\ B_{\max}$ & critical batch; capacity-limited batch & Eqs.~\eqref{eq:bdag}, \eqref{eq:bmax}\\
$L,\ L_c,\ L^\ast$ & context length; compute/KV and weight/KV crossovers & Eqs.~\eqref{eq:tkv}, \eqref{eq:Lc}, \eqref{eq:Lstar}\\
$\kappa,\ \kappa^\star$ & KV bytes per token (whole model); its ceiling & Eqs.~\eqref{eq:tkv}, \eqref{eq:kstar}\\
$\Wb$ & weight bytes read per step & Eq.~\eqref{eq:tw}\\
$\BW,\ \FL,\ \mathrm{HBM}$ & memory bandwidth, peak FLOP/s, memory capacity & Sec.~\ref{sec:roofline}\\
$R,\ R_{\mathrm{eff}}$ & ridge point $\FL/\BW$; with MFU applied & Sec.~1, Eq.~\eqref{eq:Lc}\\
$\MFU,\ \eta$ & model FLOP utilisation; inefficiency $1/\MFU$ & Eqs.~\eqref{eq:tc}, \eqref{eq:lifecycle}\\
$H,\ H_{\mathrm{kv}},\ d_{\mathrm{head}},\ d_c,\ d^R_h$ & query heads, KV heads, head width, MLA latent and rotary widths & Sec.~\ref{sec:attention}\\
$P,\ M$ & pipeline stages, microbatches & Eq.~\eqref{eq:bubble}\\
$D_{\mathrm{pt}},\ D_{\mathrm{RL}},\ D_{\mathrm{inf}}$ & pretraining, RL, inference tokens & Eq.~\eqref{eq:lifecycle}\\
$\Pout,\ k,\ m,\ c_{\mathrm{GPU\text{-}s}}$ & output price; \$/Mtok per B active; margin; GPU cost/s & Sec.~\ref{sec:inversion}\\
\bottomrule
\end{tabular}
\end{center}


\vspace{6pt}\noindent{\footnotesize Prices and specifications as of 11 November 2026 and subject to change. Parameter estimates for closed-weight models are inferred, not disclosed, and should be read as order-of-magnitude brackets. The views expressed are the author's own.}

\begin{thebibliography}{99}\small
\setlength{\itemsep}{1pt}
\bibitem{agrawal2024} A.~Agrawal, N.~Kedia, A.~Panwar, J.~Mohan, N.~Kwatra, B.~S.~Gulavani, A.~Tumanov, and R.~Ramjee. Taming throughput--latency tradeoff in LLM inference with Sarathi-Serve. In \emph{OSDI '24}, 2024. arXiv:2403.02310.
\bibitem{ainslie2023} J.~Ainslie, J.~Lee-Thorp, M.~de~Jong, Y.~Zemlyanskiy, F.~Lebr\'on, and S.~Sanghai. GQA: Training generalized multi-query transformer models from multi-head checkpoints. In \emph{EMNLP}, 2023. arXiv:2305.13245.
\bibitem{anthropiceffort} Anthropic. Effort. Claude Platform documentation, 2026. \url{https://platform.claude.com/docs/en/build-with-claude/effort}. Accessed 11 November 2026.
\bibitem{anthropicpricing} Anthropic. Pricing. Claude Platform documentation, 2026. \url{https://platform.claude.com/docs/en/about-claude/pricing}. Accessed 11 November 2026.
\bibitem{dao2022} T.~Dao, D.~Y.~Fu, S.~Ermon, A.~Rudra, and C.~R\'e. FlashAttention: Fast and memory-efficient exact attention with IO-awareness. In \emph{NeurIPS}, 2022. arXiv:2205.14135.
\bibitem{deepseekv2} DeepSeek-AI. DeepSeek-V2: A strong, economical, and efficient mixture-of-experts language model. arXiv:2405.04434, 2024. Introduces multi-head latent attention.
\bibitem{deepseekv3} DeepSeek-AI. DeepSeek-V3 technical report. arXiv:2412.19437, 2024. 671\,B total, 37\,B active; 61 layers.
\bibitem{deepseekr1} DeepSeek-AI. DeepSeek-R1: Incentivizing reasoning capability in LLMs via reinforcement learning. arXiv:2501.12948, 2025.
\bibitem{fedus2022} W.~Fedus, B.~Zoph, and N.~Shazeer. Switch Transformers: Scaling to trillion parameter models with simple and efficient sparsity. \emph{JMLR}, 23(120):1--39, 2022. arXiv:2101.03961.
\bibitem{gemma3} Gemma Team. Gemma 3 technical report. arXiv:2503.19786, 2025.
\bibitem{geiping2025} J.~Geiping, S.~McLeish, N.~Jain, J.~Kirchenbauer, S.~Singh, B.~R.~Bartoldson, B.~Kailkhura, A.~Bhatele, and T.~Goldstein. Scaling up test-time compute with latent reasoning: A recurrent depth approach. arXiv:2502.05171, 2025.
\bibitem{getdeploying} GetDeploying. NVIDIA GB300 vs.\ NVIDIA Vera Rubin: specifications. \url{https://getdeploying.com/gpus/nvidia-gb300-vs-nvidia-vera-rubin}. Accessed 11 November 2026. Compilation of vendor figures.
\bibitem{llama3} A.~Grattafiori et al. The Llama 3 herd of models. arXiv:2407.21783, 2024.
\bibitem{hoffmann2022} J.~Hoffmann, S.~Borgeaud, A.~Mensch, et al. Training compute-optimal large language models. In \emph{NeurIPS}, 2022. arXiv:2203.15556.
\bibitem{huang2019} Y.~Huang, Y.~Cheng, A.~Bapna, O.~Firat, M.~X.~Chen, D.~Chen, H.~Lee, J.~Ngiam, Q.~V.~Le, Y.~Wu, and Z.~Chen. GPipe: Efficient training of giant neural networks using pipeline parallelism. In \emph{NeurIPS}, 2019. arXiv:1811.06965.
\bibitem{jiang2024} A.~Q.~Jiang, A.~Sablayrolles, A.~Roux, et al. Mixtral of experts. arXiv:2401.04088, 2024. 46.7\,B total, 12.9\,B active.
\bibitem{kaplan2020} J.~Kaplan, S.~McCandlish, T.~Henighan, et al. Scaling laws for neural language models. arXiv:2001.08361, 2020.
\bibitem{kimik2} Kimi Team. Kimi K2: Open agentic intelligence. arXiv:2507.20534, 2025. 1\,T total, 32\,B active.
\bibitem{kimik3} Moonshot AI. Kimi K3 model card, configuration, and API pricing, 2026; as summarised by SemiAnalysis InferenceX, \url{https://inferencex.semianalysis.com/model/kimi-k3}, and Together AI, \url{https://www.together.ai/models/kimi-k3}. Accessed 11 November 2026. 2.8\,T total, 104\,B active, 93 layers (69 KDA, 24 gated MLA), MXFP4 expert weights; \$3/\$15 per Mtok.
\bibitem{kimilinear} Kimi Team. Kimi Linear: An expressive, efficient attention architecture. arXiv:2510.26692, 2025.
\bibitem{klockwood} G.~K.~Lockwood. NVIDIA B200. \url{https://glennklockwood.com/garden/processors/b200}. Accessed 11 November 2026. Compilation of vendor figures.
\bibitem{kwon2023} W.~Kwon, Z.~Li, S.~Zhuang, Y.~Sheng, L.~Zheng, C.~H.~Yu, J.~E.~Gonzalez, H.~Zhang, and I.~Stoica. Efficient memory management for large language model serving with PagedAttention. In \emph{SOSP}, 2023. arXiv:2309.06180.
\bibitem{lepikhin2020} D.~Lepikhin, H.~Lee, Y.~Xu, D.~Chen, O.~Firat, Y.~Huang, M.~Krikun, N.~Shazeer, and Z.~Chen. GShard: Scaling giant models with conditional computation and automatic sharding. In \emph{ICLR}, 2021. arXiv:2006.16668.
\bibitem{leviathan2023} Y.~Leviathan, M.~Kalman, and Y.~Matias. Fast inference from transformers via speculative decoding. In \emph{ICML}, 2023. arXiv:2211.17192.
\bibitem{liu2023} Z.~Liu, A.~Desai, F.~Liao, W.~Wang, V.~Xie, Z.~Xu, A.~Kyrillidis, and A.~Shrivastava. Scissorhands: Exploiting the persistence of importance hypothesis for LLM KV cache compression at test time. In \emph{NeurIPS}, 2023. arXiv:2305.17118.
\bibitem{muennighoff2025} N.~Muennighoff, Z.~Yang, W.~Shi, X.~L.~Li, L.~Fei-Fei, H.~Hajishirzi, L.~Zettlemoyer, P.~Liang, E.~Cand\`es, and T.~Hashimoto. s1: Simple test-time scaling. arXiv:2501.19393, 2025.
\bibitem{narayanan2021} D.~Narayanan, M.~Shoeybi, J.~Casper, et al. Efficient large-scale language model training on GPU clusters using Megatron-LM. In \emph{SC '21}, 2021. arXiv:2104.04473.
\bibitem{nvidiah100} NVIDIA. H100 Tensor Core GPU datasheet, 2023.
\bibitem{nvidiablackwell} NVIDIA. HGX B200 and GB300 NVL72 product specifications, 2025.
\bibitem{openaigpt56} OpenAI. GPT-5.6 Sol model page. \url{https://developers.openai.com/api/docs/models/GPT-5.6}. Accessed 11 November 2026.
\bibitem{openaipricing} OpenAI. API pricing. \url{https://developers.openai.com/api/docs/pricing}. Accessed 11 November 2026.
\bibitem{openrouter} OpenRouter. Reasoning tokens. \url{https://openrouter.ai/docs/use-cases/reasoning-tokens}. Accessed 11 November 2026.
\bibitem{patelpope2026} D.~Patel and R.~Pope. Reiner Pope -- The math behind how LLMs are trained and served. \emph{Dwarkesh Podcast}, 29 April 2026. Blackboard lecture on the decode roofline, optimal batch size for sparse models, rack-scale MoE layout, pipelining, and deductions from API pricing. Primary source for the framework.
\bibitem{pope2023} R.~Pope, S.~Douglas, A.~Chowdhery, J.~Devlin, J.~Bradbury, A.~Levskaya, J.~Heek, K.~Xiao, S.~Agrawal, and J.~Dean. Efficiently scaling Transformer inference. In \emph{MLSys}, 2023. arXiv:2211.05102.
\bibitem{qwen3} Qwen Team. Qwen3 technical report. arXiv:2505.09388, 2025.
\bibitem{raposo2024} D.~Raposo, S.~Ritter, B.~Richards, T.~Lillicrap, P.~C.~Humphreys, and A.~Santoro. Mixture-of-Depths: Dynamically allocating compute in transformer-based language models. arXiv:2404.02258, 2024.
\bibitem{reddi2020} V.~J.~Reddi, C.~Cheng, D.~Kanter, P.~Mattson, G.~Schmuelling, C.-J.~Wu, et al. MLPerf inference benchmark. In \emph{ISCA}, 2020. arXiv:1911.02549.
\bibitem{sardana2024} N.~Sardana, J.~Portes, S.~Doubov, and J.~Frankle. Beyond Chinchilla-optimal: Accounting for inference in language model scaling laws. In \emph{ICML}, 2024. arXiv:2401.00448.
\bibitem{shazeer2017} N.~Shazeer, A.~Mirhoseini, K.~Maziarz, A.~Davis, Q.~Le, G.~Hinton, and J.~Dean. Outrageously large neural networks: The sparsely-gated mixture-of-experts layer. In \emph{ICLR}, 2017. arXiv:1701.06538.
\bibitem{shazeer2019} N.~Shazeer. Fast transformer decoding: One write-head is all you need. arXiv:1911.02150, 2019.
\bibitem{shoeybi2019} M.~Shoeybi, M.~Patwary, R.~Puri, P.~LeGresley, J.~Casper, and B.~Catanzaro. Megatron-LM: Training multi-billion parameter language models using model parallelism. arXiv:1909.08053, 2019.
\bibitem{snell2024} C.~Snell, J.~Lee, K.~Xu, and A.~Kumar. Scaling LLM test-time compute optimally can be more effective than scaling model parameters. arXiv:2408.03314, 2024.
\bibitem{vaswani2017} A.~Vaswani, N.~Shazeer, N.~Parmar, J.~Uszkoreit, L.~Jones, A.~N.~Gomez, L.~Kaiser, and I.~Polosukhin. Attention is all you need. In \emph{NeurIPS}, 2017. arXiv:1706.03762.
\bibitem{williams2009} S.~Williams, A.~Waterman, and D.~Patterson. Roofline: An insightful visual performance model for multicore architectures. \emph{Communications of the ACM}, 52(4):65--76, 2009.
\bibitem{yang2025} S.~Yang, J.~Kautz, and A.~Hatamizadeh. Gated Delta Networks: Improving Mamba2 with delta rule. In \emph{ICLR}, 2025. arXiv:2412.06464.
\bibitem{zhang2025} C.~Zhang, K.~Du, S.~Liu, W.~Kwon, X.~Mo, Y.~Wang, X.~Liu, K.~You, Z.~Li, M.~Long, J.~Zhai, J.~Gonzalez, and I.~Stoica. Jenga: Effective memory management for serving LLM with heterogeneity. arXiv:2503.18292, 2025.
\bibitem{zheng2024} L.~Zheng, L.~Yin, Z.~Xie, et al. SGLang: Efficient execution of structured language model programs. In \emph{NeurIPS}, 2024. arXiv:2312.07104.
\bibitem{zhong2024} Y.~Zhong, S.~Liu, J.~Chen, J.~Hu, Y.~Zhu, X.~Liu, X.~Jin, and H.~Zhang. DistServe: Disaggregating prefill and decoding for goodput-optimized large language model serving. In \emph{OSDI '24}, 2024. arXiv:2401.09670.
\end{thebibliography}
\end{document}